\documentclass[10pt,twocolumn,letterpaper]{article}
\usepackage[pagenumbers]{cvpr}

\usepackage[T1]{fontenc}
\usepackage{array}
\usepackage{microtype}
\graphicspath{{assets/}}
\newcommand{\sg}{\operatorname{sg}}
\newcommand{\rms}{\operatorname{RMS}}
\newcommand{\concat}{\operatorname{Concat}}

\definecolor{authorblue}{HTML}{1458A0}

\makeatletter

\newcommand{\figcaption}[2]{\begingroup\def\@captype{figure}\caption{#1}\label{#2}\endgroup}
\newcommand{\tabcaption}[2]{\begingroup\def\@captype{table}\caption{#1}\label{#2}\endgroup}
\makeatother
\newcounter{algorithm}
\usepackage{colortbl}
\definecolor{oursbg}{HTML}{FCE7DF}
\usepackage{tabularx}
\newcolumntype{Y}{>{\centering\arraybackslash}X}
\usepackage{multirow}

\definecolor{cvprblue}{rgb}{0.21,0.49,0.74}
\usepackage[pagebackref,breaklinks,colorlinks,allcolors=cvprblue]{hyperref}
\newcommand{\ReleaseAuthorBlock}{%
  Bo Yin\textsuperscript{1,2}\quad
  Jingyun Chang\textsuperscript{1}\quad
  Yifan Chen\textsuperscript{1}\quad
  Kaiyou Song\textsuperscript{1,}\thanks{Corresponding author.}\\[.2em]
  \textsuperscript{1}Shiyue Technology\qquad
  \textsuperscript{2}Beijing Institute of Technology%
}
\newcommand{\ReleasePDFAuthors}{Bo Yin, Jingyun Chang, Yifan Chen, Kaiyou Song}
\newcommand{\ReleaseLinks}{%
  \href{https://github.com/FCCYIN/SuTaR}{Code}%
  \enspace\textperiodcentered\enspace
  \href{https://fccyin.github.io/sutar-project/}{Demos}%
}

\hypersetup{pdftitle={SuTaR: Surrogate-Guided Tactile Residual Learning for Vision-Language-Action Models},pdfauthor={\ReleasePDFAuthors}}

\title{SuTaR: Surrogate-Guided Tactile Residual Learning\\for Vision-Language-Action Models}
\author{\ReleaseAuthorBlock}

\begin{document}
\maketitle
\begin{abstract}
Adapting pretrained vision-language-action (VLA) models to contact-rich manipulation with limited tactile demonstrations remains challenging. Action-level supervision provides only indirect guidance on how tactile features should modify the policy’s predictions. We introduce Surrogate-Guided Tactile Residual Learning (SuTaR), a post-training method that constructs explicit supervision for tactile residuals. SuTaR reuses a frozen pretrained tactile encoder and integrates its features through lightweight adapters that add contact-conditioned residuals to intermediate action-expert features. During training, a response surrogate predicts how candidate residual modifications change the policy’s flow-velocity prediction and guides a search for modifications that reduce prediction error. The current policy verifies the selected candidates, and only residuals from candidates that reduce the error become supervision targets for the adapters. The surrogate is used only during training; deployment runs the adapted policy directly. Across six UniVTAC simulation tasks, SuTaR achieves mean success rates of 72.0\% with GR00T and 69.0\% with SmolVLA, improving over the corresponding baselines by 24.7 and 41.8 percentage points, respectively. Across three real-robot tasks, SuTaR achieves 62.7\% mean success, compared with 49.3\% for tactile residual adaptation trained without surrogate guidance and 26.7\% for GR00T.
\end{abstract}
\ifdefempty{\ReleaseLinks}{}{%
\par\noindent\textbf{Resources:} \ReleaseLinks\par
}
\section{Introduction}
Pretrained vision-language-action (VLA) models transfer visual and semantic knowledge to robot control~\cite{kim2025openvla,black2025pi0}. Contact-rich manipulation additionally depends on local interactions that external cameras may not resolve: a grasp can loosen while the object remains visually stationary, and apparent alignment can conceal an obstructed insertion. Tactile sensing complements vision by exposing these contact changes~\cite{lee2020visiontouch,li2023seehearfeel}. Reliable release, insertion, and assembly require policies that use this feedback to adjust their actions.

Recent work incorporates touch into pretrained robot policies through multimodal finetuning~\cite{jones2025fuse}, execution-time action refinement~\cite{bi2025vlatouch}, and cross-sensor policy pre-training~\cite{yuan2026ftp1}. Pretrained tactile encoders also provide contact representations that can be reused across tasks~\cite{zhao2024t3}. We focus on task-level post-training: adapting an existing VLA using these representations and a limited set of tactile demonstrations, without additional large-scale tactile policy pre-training. In this setting, the central challenge is learning how tactile information should influence action generation.

The effect of an intermediate tactile correction depends on the current action-expert state and how subsequent layers transform it. Under standard action imitation, gradients train the tactile module through the final prediction error, but the objective does not provide explicit targets for the intermediate corrections themselves. Consequently, the module must learn which corrections are useful from action-level supervision alone. This motivates an additional source of supervision: residual targets whose effects on prediction have been directly evaluated by the current policy.

\begin{figure}[t]
\centering\includegraphics[width=\columnwidth]{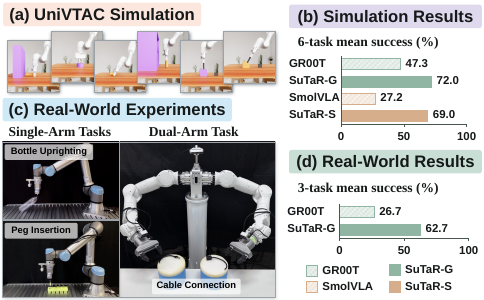}
\figcaption{SuTaR evaluation: (a) six UniVTAC~\cite{chen2026univtac} tasks; (b) simulation results; (c) two single-arm tasks and one bimanual task; (d) real-robot results. SuTaR-G and SuTaR-S denote SuTaR-GR00T and SuTaR-SmolVLA. Bars compare SuTaR-G and SuTaR-S with GR00T~\cite{nvidia2026groot} and SmolVLA~\cite{shukor2025smolvla}.}{fig:overview}
\end{figure}

We introduce \textbf{SuTaR}, \textbf{Su}rrogate-guided \textbf{Ta}ctile \textbf{R}esidual Learning, a post-training method that constructs such targets for tactile adaptation. SuTaR reuses a frozen pretrained tactile encoder and introduces lightweight adapters at intermediate layers of the VLA action expert. These adapters add contact-conditioned residuals to the hidden features while retaining the original action readout. This interface provides a compact means of adapting action generation, and SuTaR supplies explicit supervision for the residuals it produces.

During training, SuTaR searches for residual modifications that reduce the action expert's flow-velocity prediction error. Evaluating every candidate with the policy would require repeated action-expert forward passes. A conditional response surrogate instead predicts how candidate modifications change the flow-velocity prediction and supports the search at lower evaluation cost. Because these predictions are approximate, the current policy evaluates the selected candidate and checks whether it actually reduces the error. Only candidates that pass this verification supply residual targets for the tactile adapters. The observed prediction changes also train the surrogate to track the current policy's response. This process supplements the original action-imitation objective with verified residual supervision. The surrogate and candidate search are used only during training; deployment runs the adapted policy directly.

As summarized in Fig.~\ref{fig:overview}, we evaluate SuTaR on six mainstream UniVTAC~\cite{chen2026univtac} tasks and three real-robot tasks. In simulation, SuTaR achieves the highest mean success rate among the compared methods, improving the mean success rate by 24.7 percentage points over GR00T~\cite{nvidia2026groot} and 41.8 percentage points over SmolVLA~\cite{shukor2025smolvla}. On three real-robot tasks, including one bimanual task, SuTaR achieves 62.7\% mean success, compared with 26.7\% for GR00T~\cite{nvidia2026groot}, and reduces contact-related action failures.

Our contributions are threefold:
\begin{itemize}
    \item We introduce surrogate-guided residual target learning for tactile VLA adaptation, combining candidate search with current-policy verification to construct explicit supervision for intermediate tactile corrections.
    \item We instantiate this learning method through lightweight tactile adapters that reuse frozen pretrained tactile representations within the action expert, with no surrogate or candidate search required at deployment.
    \item SuTaR achieves the highest mean success rate on the mainstream UniVTAC~\cite{chen2026univtac} tasks and improved performance on contact-rich tasks for real robots manipulation.
\end{itemize}

\section{Related Work}

\subsection{VLAs with Tactile Integration}

Tactile integration enables pretrained VLAs to exploit contact information that vision alone may not resolve~\cite{huang2025tactilevla,zhang2026tacvla}.
Among the existing methods, the ways of integrating tactile information into VLAs can be classified into three types: tactile as policy inputs, tactile as internal conditioning, and tactile as execution-time feedback.
%Tactile representation pre-training provides transferable perceptual features~\cite{zhao2024t3,yang2024unitouch,feng2025anytouch}, while cross-sensor policy pre-training additionally learns transferable manipulation skills~\cite{yuan2026ftp1}.
%Existing approaches introduce tactile through policy inputs, internal conditioning, or execution-time feedback.

The most straightforward approach is to treat tactile as an additional modality input~\cite{huang2025tactilevla,zhang2026tacvla,vandermerwe2026tapvla,jones2025fuse}.
They encode tactile observations as additional modality tokens or contact annotations in visual inputs.
TAP-VLA~\cite{vandermerwe2026tapvla}, for example, overlays tactile shear cues onto RGB observations without modifying the VLA architecture.
Internal conditioning approaches modulate visual features or fuse contact information into action-related representations~\cite{morissette2026tacfilm,yu2025forcevla,li2026atvla,vanjani2026dam,tao2026foretac}.
For instance, AT-VLA~\cite{li2026atvla} adapts tactile participation to contact state and separates slow visual-language processing from high-frequency tactile feedback.
And execution-time feedback refines planning or action outputs~\cite{bi2025vlatouch,wang2026vitar}, with ViTaR~\cite{wang2026vitar} selecting and scaling bounded action corrections on top of a frozen VLA.

Tactile representation pre-training provides reusable perceptual features across sensors and tasks~\cite{zhao2024t3}.
Policy pre-training learns contact-conditioned manipulation skills across sensors and embodiments~\cite{yuan2026ftp1}.
SuTaR integrates features from a frozen pretrained tactile encoder into the action expert through lightweight residual adapters and provides explicit supervision for the tactile corrections they produce.

\subsection{Supervision Design for Policy Learning}

How to construct effective action supervision for policy learning has always been an important topic in VLAs.
Visuomotor and VLA policies primarily learn through action imitation~\cite{zhao2023act,chi2024diffusionpolicy,kim2025openvla,black2025pi0}.
In addition, complementary supervision draws on auxiliary prediction, representation constraints, and computationally generated guidance.
Observation reconstruction and future visual or tactile prediction provide auxiliary supervision for action learning~\cite{li2024crossway,wu2024gr1,cheang2024gr2,tian2025seer,wang2026univlat,chen2026ltp}, while intermediate prediction objectives and feature alignment guide representation learning~\cite{lee2015dsn,yu2025repa,shin2025deepflow,zheng2025flare}.
%For example, FLARE~\cite{zheng2025flare} aligns internal policy features with latent embeddings of future observations
%and LTP~\cite{chen2026ltp} predicts future tactile latents from intermediate action-expert features.
These objectives use perceptual targets to guide action-related representation learning.
Teacher- and planning-based methods convert additional computation into policy supervision through distillation~\cite{prasad2024consistency,wang2025onedp} or targets generated by trajectory optimization, model-predictive control, and task-and-motion planning~\cite{levine2016gps,kahn2017plato,dalal2023optimus}.
OPTIMUS~\cite{dalal2023optimus}, for example, trains visuomotor Transformers on demonstrations generated by a task-and-motion planner.
More generally, surrogate-assisted optimization reduces candidate-evaluation costs through inexpensive approximations, while evaluations of the original objective provide a direct assessment of candidate quality~\cite{booker1999surrogates,jones1998ego}.
Amortized optimization learns approximate solution mappings across related problems to reduce repeated solution costs~\cite{amos2023amortized}.

SuTaR retains the action-imitation objective and constructs supervision for internal tactile residuals through surrogate-assisted optimization.
A response surrogate estimates how residual modifications affect action prediction, and the current policy verifies whether the selected modification reduces prediction error.
The verified residual targets then supervise the tactile adapter, directly linking its learning to improved action prediction.

\section{Method}
\label{sec:method}
\subsection{Overview}
\label{sec:overview}
Flow-matching VLAs~\cite{black2025pi0,nvidia2026groot,shukor2025smolvla} pair a vision-language model (VLM) with an action expert. The VLM encodes the camera images and the language instruction; the action expert, a Transformer~\cite{vaswani2017attention} conditioned on these features and the robot state, predicts the velocity of a flow that carries Gaussian noise to an action chunk. Training regresses this velocity at noisy interpolations between demonstrated actions and noise with a flow-matching loss~\cite{lipman2022flow}, and deployment integrates the predicted velocity from noise over a few steps to obtain the executed chunk.

Figure~\ref{fig:training} follows this forward pass and marks where SuTaR intervenes. A frozen pretrained tactile encoder~\cite{zhao2024t3} turns each tactile image into a token. We place tactile adapters in intermediate action-expert layers, motivated by evidence that these representations encode information predictive of future contact states~\cite{chen2026ltp}. Each adapter lets the hidden states attend to these tokens and adds the gated result back to them. This added term is the tactile residual: a contact-conditioned correction to intermediate action features rather than a separate tactile action prediction or a direct residual action. The remaining blocks and the velocity readout are unchanged. Section~\ref{sec:interface} details this interface.

Trained with the flow-matching loss alone, the adapters receive only gradients of the final prediction error, which do not specify the residual each block should produce. SuTaR therefore constructs residual targets by searching for modifications of the injected residuals that would reduce the prediction error. Evaluating each candidate with the policy would cost another pass through the action expert, so, following surrogate-based optimization~\cite{booker1999surrogates}, a small surrogate network predicts how a candidate changes the velocity prediction, and the search runs on this surrogate; only the selected candidate is applied to the policy.

Each training iteration runs two policy forwards with identical observations, sampled noise, and flow time. This enables direct comparison of prediction errors when evaluating the residual modification. The \emph{native forward} runs the tactile-conditioned policy without any added modification; it provides the flow-matching loss and the features that condition the surrogate. The \emph{modified forward} applies the selected candidate and measures its actual effect on the prediction error. The resulting change in the velocity prediction supervises the surrogate whether or not the candidate helps, so the surrogate keeps tracking the response of the current policy. When the candidate reduces the prediction error, the complete residual at each block becomes a fixed target for the corresponding adapter. After training, the surrogate is discarded, and the adapted policy, adapters included, generates actions like the original VLA. Sections~\ref{sec:surrogate} and~\ref{sec:training} detail the surrogate and the training objectives.

\begin{figure}[t]
\centering\includegraphics[width=\columnwidth]{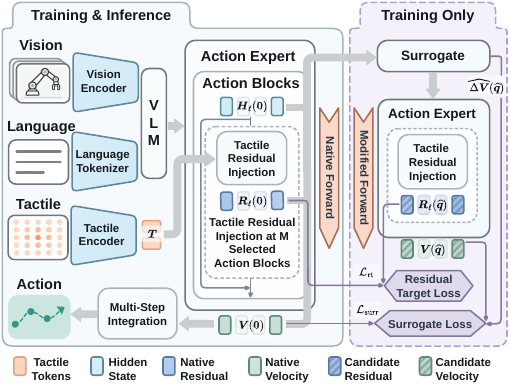}
\figcaption{SuTaR overview. The native forward supplies context for residual search; the modified forward verifies the selected modification. Their velocity difference supervises the surrogate, and accepted candidate residuals supervise the tactile adapters. Solid and hatched features, with arguments $\boldsymbol{0}$ and $\widehat{\boldsymbol{q}}$, denote native and candidate quantities. Deployment retains only the tactile-conditioned policy.}{fig:training}
\end{figure}

\subsection{Tactile Residual Interface}
\label{sec:interface}
%We use bold lowercase for vectors, bold uppercase for matrices, and unbolded symbols for scalars and parameters. 
The structure of the proposed tactile residual interface is shown in Figure~\ref{fig:adapter}.
We encode each tactile image using a frozen pretrained tactile encoder~\cite{zhao2024t3} and retain its global classification token. The resulting sequence $\boldsymbol{T}$ contains one token per available sensor view. At each of the $M=4$ injection blocks, $\boldsymbol{H}_\ell\in\mathbb R^{N_\ell\times D_\ell}$ denotes the hidden states before the local tactile residual is added. These states may already incorporate tactile information from earlier injection sites. They query the tactile tokens through a cross-attention branch, whose gated output is added to $\boldsymbol{H}_\ell$:
\begin{align}
 \boldsymbol{R}_\ell&=G_{\phi_\ell}(\boldsymbol{H}_\ell,\boldsymbol{T})
       =g_\ell(\boldsymbol{T})\operatorname{CA}_\ell(\boldsymbol{H}_\ell,\boldsymbol{T}),\nonumber\\
 \boldsymbol{H}'_\ell&=\boldsymbol{H}_\ell+\boldsymbol{R}_\ell.\label{eq:interface}
\end{align}
Here $\ell$ indexes injection sites in depth order; $N_\ell$ and $D_\ell$ denote sequence length and hidden width, and $\phi_\ell$ comprises the adapter parameters. Learned projections $\boldsymbol{W}_\ell^{\mathrm{Q}}$, $\boldsymbol{W}_\ell^{\mathrm{K}}$, and $\boldsymbol{W}_\ell^{\mathrm{V}}$ produce the attention queries $\boldsymbol{Q}_\ell^{\mathrm{att}}$, keys $\boldsymbol{K}_\ell^{\mathrm{att}}$, and values $\boldsymbol{V}_\ell^{\mathrm{att}}$. The output projection $\boldsymbol{W}_\ell^{\mathrm{O}}$ returns the attended features to width $D_\ell$. Averaging the available tactile tokens, followed by a linear layer and sigmoid, produces the scalar gate $g_\ell(\boldsymbol{T})$.

This interface preserves the hidden-state sequence and action readout without introducing a separate action or tactile expert. The frozen encoder supplies pretrained contact representations; cross-attention and gating learn their task-specific use. The design follows established ways of conditioning pretrained networks through added branches, including gated cross-attention~\cite{alayrac2022flamingo,vanjani2026dam}, decoupled cross-attention adapters~\cite{ye2023ipadapter}, and residual control branches~\cite{zhang2023controlnet}; SuTaR's contribution lies in how the injected residual is trained.

\begin{figure}[t]
\centering\includegraphics[width=\columnwidth]{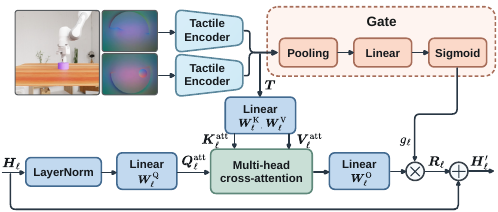}
\figcaption{Tactile residual interface at one injection site. Hidden queries attend to encoded tactile tokens. A pooled tactile feature controls the gate, and the gated output is added to the hidden states. Pooling is used for the gate; cross-attention retains the individual sensor tokens.}{fig:adapter}
\end{figure}

\subsection{Conditional Response Surrogate}
\label{sec:surrogate}
The surrogate predicts how joint residual modifications change the action expert's predicted flow velocity. We denote the hidden states, injected residuals, and velocity in a forward with modification $\boldsymbol{q}$ by $\boldsymbol{H}_\ell(\boldsymbol{q})$, $\boldsymbol{R}_\ell(\boldsymbol{q})$, and $\boldsymbol{V}(\boldsymbol{q})$. The native forward corresponds to $\boldsymbol{q}=\boldsymbol{0}$. Conditioning on its features allows the surrogate to distinguish the effects of a correction in different action contexts.

\textbf{Residual coordinates.} At site $\ell$, a fixed matrix $\boldsymbol{P}_\ell\in\mathbb R^{D_\ell\times r}$ maps low-dimensional coordinates $\boldsymbol{Q}_\ell\in\mathbb R^{N_\ell\times r}$ into a residual increment:
\begin{equation}
 \delta \boldsymbol{R}_\ell(\boldsymbol{Q}_\ell)=s_\ell \boldsymbol{Q}_\ell \boldsymbol{P}_\ell^\top.
 \label{eq:coordinates}
\end{equation}
The joint vector $\boldsymbol{q}$ concatenates $\operatorname{vec}(\boldsymbol{Q}_\ell)$ over all sites. The scale $s_\ell$, fixed during search, is the RMS magnitude of the native residual $\boldsymbol{R}_\ell(\boldsymbol{0})$ over valid intervention positions and hidden channels, denoted $\mathcal H$. Scaling makes the modification relative to the local residual magnitude. The search domain
\begin{equation}
 \mathcal Q=\{\boldsymbol{q}:\rms_{\mathcal H}(\boldsymbol{Q}_\ell \boldsymbol{P}_\ell^\top)\leq\rho,
                   \;\ell=1,\ldots,M\}
 \label{eq:domain}
\end{equation}
bounds each increment relative to its native residual scale by radius $\rho$. Searching all $N_\ell\times D_\ell$ values at each site directly would make the search and the surrogate's input high-dimensional, so the fixed maps restrict the search to an $r$-dimensional subspace per position, in which the surrogate learns how modifications affect the output.

\textbf{Policy context.} At each injection site, a context encoder combines the native hidden states $\boldsymbol{H}_\ell(\boldsymbol{0})$, normalized residual $\boldsymbol{R}_\ell(\boldsymbol{0})/s_\ell$, and predicted velocity $\boldsymbol{V}(\boldsymbol{0})$ into $\boldsymbol{C}_\ell$. These inputs describe the action expert's state, its tactile correction, and its output prediction. The encoder projects their concatenation and applies a Transformer block~\cite{vaswani2017attention} conditioned on flow time $t$. Policy features are detached, so learning the context representation updates only the surrogate. The cache $\mathcal C=\{\boldsymbol{C}_1,\ldots,\boldsymbol{C}_M\}$ is computed once and reused throughout candidate search.

\textbf{Depth-ordered response prediction.} Figure~\ref{fig:surrogate} expands the surrogate into one response block per injection site. Starting from $\boldsymbol{Z}_0=\boldsymbol{0}$, each block adds a linear embedding of the scaled coordinates $s_\ell \boldsymbol{Q}_\ell$ to the preceding response features. The context $\boldsymbol{C}_\ell$ controls feature-wise affine modulation through FiLM~\cite{perez2017film}, followed by a Transformer block that produces $\boldsymbol{Z}_\ell$. 
The blocks follow injection depth: propagating their response features allows later blocks to account for earlier modifications. Their parameters are distinct across sites.

\begin{figure}[t]
\centering\includegraphics[width=\columnwidth]{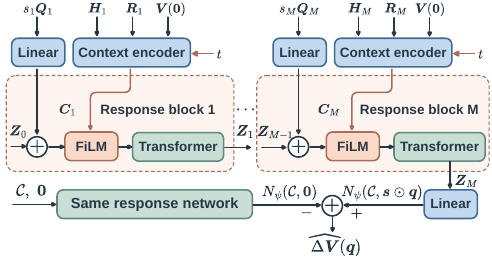}
\figcaption{Conditional response surrogate. Site-specific context encoders condition a depth-ordered sequence of response blocks through FiLM~\cite{perez2017film}. Scaled coordinates enter through linear embeddings. The same surrogate network is evaluated at candidate and zero coordinates with shared context; subtracting its outputs gives a zero-anchored velocity difference.}{fig:surrogate}
\end{figure}

A linear readout maps the final response features to action velocity. Denote this network by $N_\psi(\mathcal C,\boldsymbol{s}\odot\boldsymbol{q})$, where $\boldsymbol{s}$ repeats each site scale $s_\ell$ over its coordinates, so $\boldsymbol{s}\odot\boldsymbol{q}$ concatenates the scaled site coordinates. Evaluating the same network at candidate and zero coordinates gives
\begin{equation}
 \widehat{\Delta \boldsymbol{V}}(\boldsymbol{q})
 =N_\psi(\mathcal C,\boldsymbol{s}\odot\boldsymbol{q})-N_\psi(\mathcal C,\boldsymbol{0}).
 \label{eq:anchor}
\end{equation}
The two evaluations share parameters $\psi$ and context. Their difference enforces $\widehat{\Delta \boldsymbol{V}}(\boldsymbol{0})=\boldsymbol{0}$, matching the policy's response to zero modification. All response errors and candidate evaluations use valid action components.

\subsection{Surrogate-Guided Training}
\label{sec:training}
The two forwards in Fig.~\ref{fig:training} provide complementary supervision: policy responses train the surrogate, and verified residual targets train the deployed adapters. 
Candidate construction holds the policy and surrogate parameters fixed; search updates only residual coordinates. 
Model updates combine these targets with the flow-matching objective.

\textbf{Action supervision.} Let $o$ denote visual, language, and proprioceptive conditions and $\boldsymbol{A}\in\mathbb R^{H\times d}$ a demonstrated chunk of $H$ actions with $d$ channels. For Gaussian noise $\boldsymbol{E}\in\mathbb R^{H\times d}$ and flow time $t\in[0,1]$, we write
\begin{equation}
 \boldsymbol{X}_t=(1-t)\boldsymbol{A}+t\boldsymbol{E},\qquad \boldsymbol{U}=\boldsymbol{E}-\boldsymbol{A},
 \label{eq:flow}
\end{equation}
where $\boldsymbol{X}_t$ is the noisy action and $\boldsymbol{U}$ the target flow velocity. The native prediction is $\boldsymbol{V}(\boldsymbol{0})=F_{\theta,\phi}(o,\boldsymbol{T},\boldsymbol{X}_t,t)$, with backbone parameters $\theta$ and adapter parameters $\phi$. The flow-matching objective~\cite{lipman2022flow} is
\begin{equation}
 \mathcal L_{\mathrm{fm}}=\mathbb E\|\boldsymbol{V}(\boldsymbol{0})-\boldsymbol{U}\|_{\boldsymbol{M}}^2,
 \label{eq:fm}
\end{equation}
where $\|\cdot\|_{\boldsymbol{M}}^2$ averages squared error over valid action entries selected by the binary mask $\boldsymbol{M}\in\{0,1\}^{H\times d}$, with the backbone's original reduction across samples. This notation fixes the noise-to-action convention for the derivation; each implementation retains its backbone's flow parameterization.

\textbf{Candidate search and verification.} With cached context, the surrogate supplies the optimization objective
\begin{equation}
 \widehat{\boldsymbol{q}}\approx\arg\min_{\boldsymbol{q}\in\mathcal Q}
       \|\boldsymbol{V}(\boldsymbol{0})+\widehat{\Delta \boldsymbol{V}}(\boldsymbol{q})-\boldsymbol{U}\|_{\boldsymbol{M}}^2.
 \label{eq:search}
\end{equation}
We optimize all sites jointly and bound the decoded increments after each coordinate update. Bounded random proposals provide initial response data and continued exploration. The modified forward evaluates the selected candidate. At site $\ell$, the complete injected residual is
\begin{equation}
 \boldsymbol{R}_\ell(\widehat{\boldsymbol{q}})
 =G_{\phi_\ell}(\boldsymbol{H}_\ell(\widehat{\boldsymbol{q}}),\boldsymbol{T})
   +\delta \boldsymbol{R}_\ell(\widehat{\boldsymbol{Q}}_\ell).
 \label{eq:target}
\end{equation}
Thus, the hatched residual in Fig.~\ref{fig:training} includes both the adapter output and the searched increment. Earlier modifications affect the hidden states entering later adapters; the modified forward captures their joint effect on $\boldsymbol{V}(\widehat{\boldsymbol{q}})$.

For sample $i$, let $D_i(\boldsymbol{q})=\|\boldsymbol{V}_i(\boldsymbol{q})-\boldsymbol{U}_i\|_{\boldsymbol{M}_i}^2$. A valid candidate is accepted when
\begin{equation}
 \alpha_i=\mathbf1[D_i(\boldsymbol{0})>0]\,
     \mathbf1[D_i(\widehat{\boldsymbol{q}}_i)\leq(1-\eta)D_i(\boldsymbol{0})],
 \label{eq:accept}
\end{equation}
where $0<\eta<1$ is the required relative error reduction. Invalid samples and samples before target-learning activation have $\alpha_i=0$. Verification measures the actual prediction improvement and requires one additional policy forward per selected joint candidate, independently of the number of search iterations.

At fixed $\boldsymbol{X}_t,t$, a lower velocity error also lowers the one-step endpoint error: for $\widehat{\boldsymbol{A}}=\boldsymbol{X}_t-t\boldsymbol{V}$, $\|\widehat{\boldsymbol{A}}-\boldsymbol{A}\|_{\boldsymbol{M}}^2=t^2\|\boldsymbol{V}-\boldsymbol{U}\|_{\boldsymbol{M}}^2$. This supplies an action-related basis for candidate selection.

\textbf{Surrogate loss.} Both accepted and rejected valid candidates supply observations of the policy's response. For the set of valid samples $\mathcal V$, the surrogate minimizes
\begin{equation}
 \mathcal L_{\mathrm{surr}}=\frac{1}{|\mathcal V|}\sum_{i\in\mathcal V}
 \left\|\widehat{\Delta \boldsymbol{V}}_i(\widehat{\boldsymbol{q}}_i)
       -\sg[\boldsymbol{V}_i(\widehat{\boldsymbol{q}}_i)-\boldsymbol{V}_i(\boldsymbol{0})]\right\|_{\boldsymbol{M}_i}^2.
 \label{eq:resploss}
\end{equation}
Here $\sg$ denotes stop-gradient. Policy features and response targets are fixed, so this objective updates only the surrogate, including its context encoders. Rejected candidates remain informative: they expose the response model to modifications that fail to improve action prediction.

\textbf{Residual target loss.} An accepted candidate supplies a fixed target $\boldsymbol{R}_\ell(\widehat{\boldsymbol{q}})$ for the original adapter. At the candidate hidden state, the adapter is trained to produce this complete residual without an external increment:
\begin{equation}
\begin{split}
 \mathcal L_{\mathrm{rt}}
 &=\frac{1}{BM}\sum_{i=1}^{B}\sum_{\ell=1}^{M} \alpha_i\\
 &\quad\left\|
 \frac{G_{\phi_\ell}(\boldsymbol{H}_{i\ell}(\widehat{\boldsymbol{q}}_i),\boldsymbol{T}_i)
       -\sg[\boldsymbol{R}_{i\ell}(\widehat{\boldsymbol{q}}_i)]}{s_{i\ell}}
 \right\|_{\mathcal H_i}^{2}.
\end{split}
 \label{eq:targetloss}
\end{equation}
The cached inputs $\boldsymbol{H}_{i\ell}(\widehat{\boldsymbol{q}}_i)$ and $\boldsymbol{T}_i$ are detached in this objective; gradients update only $\phi$. Here $B$ is the batch size, $M$ is the number of injection sites, and $\|\cdot\|_{\mathcal H_i}^2$ averages valid hidden entries. Rejected samples contribute zero to the full-batch average. Matching the candidate inputs is important because earlier residual modifications alter downstream hidden states. Learning the verified residual at those inputs transfers the correction into the adapter itself.

Policy training combines the original flow-matching objective with residual-target supervision:
\begin{equation}
 \mathcal L_{\mathrm{policy}}=\mathcal L_{\mathrm{fm}}+0.1\mathcal L_{\mathrm{rt}},
 \label{eq:joint}
\end{equation}
Residual-target supervision is confined to the adapters; flow supervision trains the enabled policy parameters. A separate optimizer updates $\psi$ using Eq.~\eqref{eq:resploss}. Algorithm~\ref{alg:sutar} summarizes one training iteration.

\begin{figure}[t]
\refstepcounter{algorithm}\label{alg:sutar}
\small\hrule\vspace{4pt}
\textbf{Algorithm \thealgorithm: SuTaR training iteration}
\par\vspace{3pt}
\begin{tabular}{@{}r@{\quad}p{0.9\columnwidth}@{}}
1&Sample $(o,\boldsymbol{T},\boldsymbol{A})$, noise $\boldsymbol{E}$, and time $t$; form $\boldsymbol{X}_t,\boldsymbol{U}$ using Eq.~\eqref{eq:flow}.\\
2&Native forward: obtain $\boldsymbol{V}(\boldsymbol{0})$, $\{\boldsymbol{H}_\ell(\boldsymbol{0}),\boldsymbol{R}_\ell(\boldsymbol{0})\}$, and $\mathcal L_{\mathrm{fm}}$ in Eq.~\eqref{eq:fm}.\\
3&Encode $\mathcal C$ from detached policy features; fix scales $\boldsymbol{s}$.\\
4&After warm-up, fix $\mathcal C$ and search for $\widehat{\boldsymbol{q}}$ with Eq.~\eqref{eq:search}; retain random exploration.\\
5&Otherwise, sample bounded random coordinates.\\
6&Modified forward: obtain $\boldsymbol{V}(\widehat{\boldsymbol{q}})$, $\boldsymbol{H}_\ell(\widehat{\boldsymbol{q}})$, and complete residuals $\boldsymbol{R}_\ell(\widehat{\boldsymbol{q}})$ in Eq.~\eqref{eq:target}.\\
7&After target-learning activation, accept valid samples with $D_i(\boldsymbol{0})>0$ and $D_i(\widehat{\boldsymbol{q}}_i)\leq(1-\eta)D_i(\boldsymbol{0})$; see Eq.~\eqref{eq:accept}.\\
8&Fit adapters at fixed candidate inputs using $\mathcal L_{\mathrm{rt}}$ in Eq.~\eqref{eq:targetloss}; update the policy with Eq.~\eqref{eq:joint}.\\
9&Update the surrogate using $\mathcal L_{\mathrm{surr}}$ in Eq.~\eqref{eq:resploss} from all valid candidates.\\
\end{tabular}
\vspace{4pt}\hrule
\end{figure}

\section{Experiments}
\label{sec:experiments}
We evaluate SuTaR on six simulated manipulation tasks and three real-robot tasks. Simulation assesses performance across two VLA backbones; single-arm and bimanual experiments examine contact-sensitive execution. Ablations assess the contributions of SuTaR's components.

\subsection{Experimental Setup}
\label{sec:setup}
\textbf{Policy implementations.} SuTaR-G and SuTaR-S use GR00T N1.7-3B~\cite{nvidia2026groot} and SmolVLA~\cite{shukor2025smolvla}, respectively. The SmolVLA implementation uses SmolVLM2-500M-Video-Instruct~\cite{marafioti2025smolvlm}. Both variants use frozen T3 tactile features~\cite{zhao2024t3}, four residual injection sites, 32-dimensional search coordinates, and a response surrogate of width 128. 
The native action layout and flow parameterization are preserved. 
For each task, the methods evaluated in this work share demonstrations, visual inputs, and execution settings. 
The adapters and response surrogate are learned during task-level post-training, without additional large-scale tactile policy pre-training.

\textbf{Simulation protocol.} We use six mainstream contact-dependent UniVTAC~\cite{chen2026univtac} tasks following~\cite{yuan2026ftp1}: Lift Bottle, Pull-out Key, Lift Can, Put Bottle in Shelf, Insert Hole, and Insert Tube. They cover grasp stabilization, pose adjustment, extraction, and insertion. 
%We exclude Grasp Classify, which emphasizes tactile discrimination and approaches saturation, and Insert HDMI, whose demonstrations provide little corrective contact interaction~\cite{chen2026univtac,yuan2026ftp1}. 
Each retains its original success criterion and action budget, including 300 actions for Lift Can and Put Bottle in Shelf. The models evaluated in this work are trained on 50 demonstrations per task for 20,000 steps with batch size 64. Each method is evaluated for 100 trials per task; means weight the six tasks equally.

\textbf{Comparison methods.} GR00T~\cite{nvidia2026groot} and SmolVLA~\cite{shukor2025smolvla} are trained on the same task demonstrations with their original visual, language, and proprioceptive inputs, without tactile observations. TRA-G and TRA-S denote tactile residual adaptation (TRA) on GR00T~\cite{nvidia2026groot} and SmolVLA~\cite{shukor2025smolvla}, trained with flow supervision alone; they are SuTaR without surrogate-guided targets. SuTaR adds policy-verified residual targets to this objective; the deployed tactile architecture is shared.
Table~\ref{tab:simulation} also includes published results from UniVTAC~\cite{chen2026univtac} and FTP-1~\cite{yuan2026ftp1}, covering visuomotor policies, pretrained VLAs, and tactile policies. 
%Asterisks identify results taken from the cited sources; all other results are evaluated in this work.

\begin{table*}[t]
\centering\small
\tabcaption{Simulation Success Rates}{tab:simulation}
\setlength{\tabcolsep}{3pt}\renewcommand{\arraystretch}{1.15}
\begin{tabularx}{\textwidth}{lYYYYYYY}\toprule
Method&Lift Bottle&Pull-out Key&Lift Can&Put Bottle&Insert Hole&Insert Tube&Mean\\\midrule
ACT$^{*}$~\cite{zhao2023act}&42&28&20&28&19&45&30.3\\
$\pi_{0.5}$$^{*}$~\cite{black2025pi05}&97&38&\textbf{72}&16&31&41&49.2\\
UniVTAC-ACT$^{*}$~\cite{chen2026univtac}&71&46&29&31&24&56&42.8\\
Tactile-VLA$^{*}$~\cite{huang2025tactilevla}&97&32&15&10&41&56&41.8\\
FTP-$\pi_{0.5}$$^{*}$~\cite{yuan2026ftp1}&77&30&26&19&47&72&45.2\\
FTP-1$^{*}$~\cite{yuan2026ftp1}&97&48&65&\textbf{47}&64&79&66.7\\
SmolVLA~\cite{shukor2025smolvla}&75&16&3&12&20&37&27.2\\
TRA-S&86&45&1&16&50&42&40.0\\
\rowcolor{oursbg}SuTaR-S (Ours)&98&\textbf{66}&38&18&94&\textbf{100}&69.0\\
GR00T~\cite{nvidia2026groot}&82&23&23&29&38&89&47.3\\
TRA-G&92&32&38&35&72&92&60.2\\
\rowcolor{oursbg}SuTaR-G (Ours)&\textbf{100}&55&43&36&\textbf{98}&\textbf{100}&\textbf{72.0}\\
 
\bottomrule\end{tabularx}
\par\smallskip{\footnotesize\raggedright\textbf{Note:} Success (\%). Our evaluations use 100 trials per method and task. $^{*}$Published results: ACT and UniVTAC-ACT from UniVTAC~\cite{chen2026univtac}; $\pi_{0.5}$, Tactile-VLA, FTP-$\pi_{0.5}$, and FTP-1 from FTP-1~\cite{yuan2026ftp1}. All other results are evaluated in this work. TRA-G and TRA-S denote tactile residual adaptation controls (see Comparison methods). Put Bottle denotes Put Bottle in Shelf. Bold marks column maxima; shaded rows denote SuTaR.\par}
\end{table*}

\subsection{Simulation Results}
\label{sec:simulation}
Table~\ref{tab:simulation} compares SuTaR with GR00T~\cite{nvidia2026groot}, SmolVLA~\cite{shukor2025smolvla}, and TRA controls. SuTaR-G raises six-task mean success over TRA-G from 60.2\% to 72.0\%, and SuTaR-S raises it over TRA-S from 40.0\% to 69.0\%. Substantial gains appear on Insert Hole (72\% to 98\% for SuTaR-G, 50\% to 94\% for SuTaR-S) and Pull-out Key (32\% to 55\% and 45\% to 66\%), while Lift Bottle and Insert Tube reach at least 98\% for both SuTaR variants. The gains remain limited on Put Bottle for both backbones under the original 300-action budget.

\textbf{Contact-sensitive adjustment.} Insert Hole requires a suitable insertion pose that visual observations alone do not reliably identify~\cite{chen2026univtac}. Tactile adaptation supplies additional alignment cues: TRA-G improves on GR00T~\cite{nvidia2026groot} from 38\% to 72\%, and TRA-S improves on SmolVLA~\cite{shukor2025smolvla} from 20\% to 50\%. SuTaR's further gains, to 98\% and 94\%, indicate the value of learning how these cues influence action prediction. In Insert Tube, the observed improvement concerns continued advancement after entry and the stability of the tube relative to the gripper, rather than initial alignment alone.

Pull-out Key emphasizes extraction timing and orientation~\cite{chen2026univtac}. The key rotates at the start of the task, and tactile feedback helps identify a configuration that permits withdrawal. Recorded SuTaR executions exhibit more suitable angular adjustments before extraction than TRA. This behavior offers a task-level interpretation of the larger gains on this task (from 32\% to 55\% for SuTaR-G and from 45\% to 66\% for SuTaR-S): learning the residual response improves how contact information influences the withdrawal motion.

\textbf{Action budget.} SuTaR improves on TRA-G by only 5 and 1 points on Lift Can and Put Bottle, and SuTaR-S raises Put Bottle only from 16\% to 18\%; the exception is Lift Can for SuTaR-S, which rises from 1\% to 38\% from a much lower baseline. Many failures on these tasks end at the 300-action limit, so success depends on completion speed as well as contact reliability, which bounds what contact-aware corrections can add.

\subsection{Real-Robot Evaluation}
\label{sec:hardware}
\textbf{Tasks and protocol.} We compare SuTaR-G with GR00T~\cite{nvidia2026groot} and TRA-G on two single-arm tasks using a UR platform and one bimanual task using a Tianji platform, both equipped with Xense visuo-tactile grippers. Each method has 25 trials per task, with the same demonstrations, visual inputs, execution settings, and initialization protocol. Bottle positions are randomized; peg and connector tasks use fixed initial configurations.

In \emph{Bottle Uprighting}, the robot grasps a bottle by its cap, lifts it, and progressively releases the gripper to allow reorientation before placing it upright. Success requires the bottle to stand on the table after complete release. In \emph{Peg Insertion}, the robot starts with a grasped 23\,mm peg and must insert it at least 10\,mm into a 25\,mm hole within 90\,s. The diametral clearance is 2\,mm. In \emph{Cable Connection}, two arms grasp an Ethernet plug and socket, align and mate them in the air, and return the connected assembly to the table. These tasks require release coordination, contact-dependent insertion, and bilateral pose adjustment, respectively.

\textbf{Task performance.} SuTaR-G achieves 62.7\% mean success, compared with 49.3\% for TRA-G and 26.7\% for GR00T~\cite{nvidia2026groot} (Table~\ref{tab:hardware}). It improves all three tasks over TRA-G, with the largest gain on peg insertion, from 64\% to 84\%; the gains on bottle uprighting and cable connection amount to two and three trials, respectively. The same table reports failed trials containing the specified contact-related action errors. Their counts decline under SuTaR across all tasks, so the gains coincide with fewer errors in the manipulation phases that tactile corrections target.

\begin{table}[t]
\centering\small
\tabcaption{Real-Robot Results}{tab:hardware}
\setlength{\tabcolsep}{2.8pt}\renewcommand{\arraystretch}{1.15}
\begin{tabular}{lcccccccc}\toprule
&\multicolumn{2}{c}{Bottle}&\multicolumn{2}{c}{Peg}&\multicolumn{2}{c}{Cable}&\multicolumn{2}{c}{Overall}\\
\cmidrule(lr){2-3}\cmidrule(lr){4-5}\cmidrule(lr){6-7}\cmidrule(lr){8-9}
Method&SR$\uparrow$&CF$\downarrow$&SR$\uparrow$&CF$\downarrow$&SR$\uparrow$&CF$\downarrow$&Mean$\uparrow$&Total$\downarrow$\\\midrule
GR00T~\cite{nvidia2026groot}&32&13&40&15&8&16&26.7&44\\
TRA-G&60&4&64&7&24&9&49.3&20\\
\rowcolor{oursbg}SuTaR-G&\textbf{68}&\textbf{2}&\textbf{84}&\textbf{3}&\textbf{36}&\textbf{4}&\textbf{62.7}&\textbf{9}\\
 
\bottomrule\end{tabular}
\par\smallskip{\footnotesize\raggedright\textbf{Note:} 25 trials per method and task. SR: success rate (\%); CF: failed trials with contact-related action errors, manually labeled by the authors and counted at most once per trial: release errors (Bottle), uncoordinated advancement and correction (Peg), and ineffective mating adjustment (Cable). CF is a subset of all failures. Overall reports mean SR and total CF. TRA-G denotes the tactile residual adaptation control (see Comparison methods). Bold marks the best value in each column. Shaded row: SuTaR.\par}
\end{table}

\begin{figure*}[t]
\centering\includegraphics[width=\textwidth]{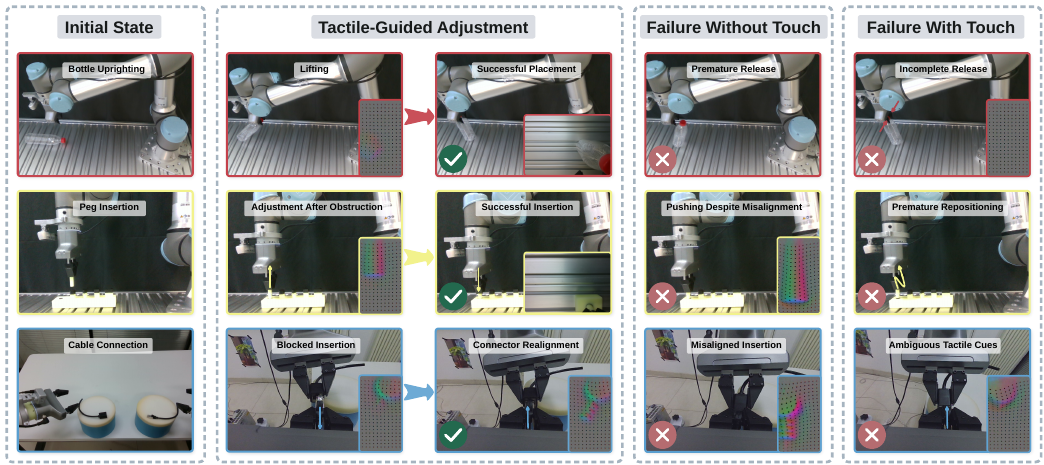}
\figcaption{Representative real-robot contact behaviors. Rows show bottle uprighting, peg insertion, and cable connection; columns show initialization, effective tactile-guided adjustment, failures without touch, and failures despite tactile input. Columns illustrate distinct events rather than a single continuous rollout. Insets contain synchronized tactile observations; these are recorded but not supplied to the no-touch policy. Success and failure phenomena can occur in both tactile-conditioned methods.}{fig:real}
\end{figure*}

\textbf{Release coordination.} Successful SuTaR executions coordinate gripper opening with bottle reorientation and placement. Without touch, premature opening can release the bottle before it becomes upright. Tactile-conditioned policies can still release prematurely or retain a grip after uprighting. In the latter case, the tactile image can approach a no-contact appearance even while the bottle remains held. The reduced release-error count under SuTaR is consistent with improved use of the available contact conditions. Missed cap grasps and disturbance during placement remain additional failure sources.

\textbf{Insertion and correction.} On peg insertion, no-touch failures include continued downward motion despite misalignment, visibly deflecting the peg and deforming the tactile elastomer. Effective tactile-conditioned execution adjusts after obstruction and then resumes advancement. A different failure, observed with tactile input, consists of repositioning before effective peg--hole contact and repeatedly adjusting without insertion progress until timeout. The distinction is therefore when correction is initiated and when advancement resumes, rather than whether the policy adjusts at all. Grasp-induced deformation may complicate this decision even when actual obstruction produces a clear tactile change. SuTaR reduces the frequency of these action failures, although three of its four failed trials retain such errors.

\textbf{Bimanual mating.} Successful SuTaR executions realign the connectors after blocked insertion and retry mating. No-touch failures include insertion despite pose mismatch; tactile-conditioned failures can instead involve ineffective corrections when contact changes are difficult to associate with relative connector motion. Because tactile images reflect both grasping and mating, visually similar signals can accompany different corrective requirements. The reduction from nine to four contact-related failures under SuTaR supports more reliable mating adjustment, while its 36\% success rate also exposes the remaining difficulty of coordinated grasping and alignment.

The failures despite tactile input in Fig.~\ref{fig:real} expose a gap between observing contact and producing an effective correction. Their lower frequency under SuTaR is consistent with its training objective, which reinforces residual modifications that the current policy converts into improved action predictions. The aggregate results and representative behaviors are compatible with this mechanism but do not isolate it.

\subsection{Ablation Studies}
\label{sec:ablation}
We replace optimized proposals with \emph{random search}, and separately restrict the surrogate to \emph{residual-only context}, removing hidden-state and predicted-velocity features. Both retain policy verification and residual-target learning. Table~\ref{tab:ablation} reports simulation and real-robot results using the same definitions.

Random search reduces real-robot mean success from 62.7\% to 52.0\%, with fewer successful peg insertions and cable connections; bottle uprighting is an exception, improving by one trial. In simulation, it lowers SuTaR-S success on all six tasks, by 3 to 44 points, to a six-task mean of 44.0\% against 69.0\%. Random search thus retains little of SuTaR's gain over its TRA control, which reaches 40.0\% in simulation (TRA-S) and 49.3\% on real robots (TRA-G).

Residual-only context reduces real-robot mean success from 62.7\% to 38.7\%, with cable connection declining from 36\% to 0\%, and lowers SuTaR-S success on all six simulation tasks by 6 to 44 points, to a mean of 42.7\%. Removing hidden-state and flow-prediction features from the surrogate context thus removes most of the benefit of surrogate-guided learning; on real robots, the variant falls below TRA-G (49.3\%).

\begin{table}[t]
\centering\small
\tabcaption{Component Ablations}{tab:ablation}
\setlength{\tabcolsep}{4.5pt}\renewcommand{\arraystretch}{1.15}
\setlength{\aboverulesep}{0pt}\setlength{\belowrulesep}{0pt}
\begin{tabular}{clccc}\toprule
&Task&\cellcolor{oursbg}SuTaR&Random&Residual-only\\\midrule
\multirow{7}{*}{Simulation}&Lift Bottle&\cellcolor{oursbg}\textbf{98}&86&83\\
&Pull-out Key&\cellcolor{oursbg}\textbf{66}&44&43\\
&Lift Can&\cellcolor{oursbg}\textbf{38}&5&7\\
&Put Bottle&\cellcolor{oursbg}\textbf{18}&15&12\\
&Insert Hole&\cellcolor{oursbg}\textbf{94}&58&55\\
&Insert Tube&\cellcolor{oursbg}\textbf{100}&56&56\\
&Mean&\cellcolor{oursbg}\textbf{69.0}&44.0&42.7\\
\midrule
\multirow{4}{*}{Real robot}&Bottle&\cellcolor{oursbg}68&\textbf{72}&64\\
&Peg&\cellcolor{oursbg}\textbf{84}&64&52\\
&Cable&\cellcolor{oursbg}\textbf{36}&20&0\\
&Mean&\cellcolor{oursbg}\textbf{62.7}&52.0&38.7\\
 
\bottomrule\end{tabular}
\par\smallskip{\footnotesize\raggedright\textbf{Note:} Success (\%). Simulation: SuTaR-S variants, 100 trials per task; real robot: SuTaR-G variants, 25 trials per task. Random replaces coordinate optimization with bounded random proposals. Residual-only removes hidden states and predicted velocity from the response context. Bold marks the highest value; the shaded column denotes SuTaR.\par}
\end{table}

\section{Conclusion}
We presented SuTaR, a post-training method that supplements action imitation with explicit supervision for intermediate tactile residuals. A response surrogate guides residual search, the current policy verifies candidates against flow-velocity prediction error, and accepted residuals supervise lightweight tactile adapters. Deployment runs the adapted policy without the surrogate or candidate search. Experiments on six simulation tasks and three real-robot tasks show gains over both VLA baselines and tactile residual adaptation controls, supporting the value of verified residual supervision.

\textbf{Limitations and Future Work.} Lower prediction error does not guarantee successful manipulation. Mistimed corrections and ineffective alignment persist despite tactile input (Fig.~\ref{fig:real}). Future work could incorporate contact history and subsequent task progress into residual supervision.

{
    \small
    \bibliographystyle{ieeenat_fullname}
    \bibliography{references_cvpr}
}

% Start the ordinary lettered appendix on a fresh page in the same preprint.
\clearpage
\backrefsetup{disable}
\appendix
\section*{Appendix}
% Sources consulted on 2026-11-18 for supplementary-material organization:
% FTP-1 v1, App. D and E.2: https://arxiv.org/html/2606.13102v1
% SmolVLA v1, Sec. 4.3: https://arxiv.org/html/2506.01844v1
% DeepFlow, ICCV 2025 supplement, App. A.2--A.3:
% https://openaccess.thecvf.com/content/ICCV2025/supplemental/Shin_Deeply_Supervised_Flow-Based_ICCV_2025_supplemental.pdf
\section{Analysis of Residual Target Learning}
\label{app:analysis}

\subsection{Tactile conditioning and the velocity response}
For the squared loss in Eq.~\eqref{eq:fm}, let $\mathcal X=(o,\boldsymbol X_t,t,\boldsymbol M)$ collect the non-tactile inputs and the supervision mask. The optimal velocity predictions without and with tactile observations are $f_0=\mathbb E[\boldsymbol U\mid\mathcal X]$ and $f_T=\mathbb E[\boldsymbol U\mid\mathcal X,\boldsymbol T]$ on valid action entries. Conditional on $(\mathcal X,\boldsymbol T)$, the error $\boldsymbol U-f_T$ has zero mean. Expanding $\boldsymbol U-f_0=(\boldsymbol U-f_T)+(f_T-f_0)$ therefore gives
\begin{equation}
 \mathbb E\|\boldsymbol U-f_0\|_{\boldsymbol M}^2-
 \mathbb E\|\boldsymbol U-f_T\|_{\boldsymbol M}^2
 =\mathbb E\|f_T-f_0\|_{\boldsymbol M}^2 .
 \label{eq:bayes}
\end{equation}
The right-hand side measures how much touch changes the optimal prediction. TRA introduces the tactile correction through intermediate action-expert features.

To relate these features to the output, fix the observations, noisy action, flow time, and policy parameters. Let $\boldsymbol J_\ell$ be the Jacobian of the vectorized velocity with respect to an additive residual at site $\ell$, evaluated at zero external modification. For small increments $\delta\boldsymbol R_\ell$ from Eq.~\eqref{eq:coordinates}, local twice continuous differentiability gives
\begin{equation}
\begin{aligned}
 \operatorname{vec}\!\left[\boldsymbol V(\boldsymbol q)-\boldsymbol V(\boldsymbol 0)\right]
 &=\sum_{\ell=1}^M \boldsymbol J_\ell\operatorname{vec}(\delta\boldsymbol R_\ell)\\
 &\quad+O\!\left(\sum_{\ell=1}^M\|\delta\boldsymbol R_\ell\|_{\mathrm F}^2\right).
\end{aligned}
 \label{eq:localresponse}
\end{equation}
Each Jacobian includes the effect of an increment on downstream tactile adapters. The SuTaR surrogate predicts the joint velocity response to finite increments across the selected sites.

\subsection{Verification of the joint residual modification}
For one sample, let $\boldsymbol B=\boldsymbol V(\boldsymbol 0)-\boldsymbol U$ be the native velocity error and $\Delta\boldsymbol V=\boldsymbol V(\boldsymbol q)-\boldsymbol V(\boldsymbol 0)$ the policy response to a candidate. Expanding $D(\boldsymbol q)=\|\boldsymbol B+\Delta\boldsymbol V\|_{\boldsymbol M}^2$ gives the measured gain
\begin{equation}
 D(\boldsymbol 0)-D(\boldsymbol q)
 =-2\langle\boldsymbol B,\Delta\boldsymbol V\rangle_{\boldsymbol M}
   -\|\Delta\boldsymbol V\|_{\boldsymbol M}^2 .
 \label{eq:verifiedgain}
\end{equation}
The gain is positive when the response has a sufficiently large component opposite to the native error. For the one-step action estimate in Sec.~\ref{sec:training}, $\widehat{\boldsymbol A}-\boldsymbol A=-t(\boldsymbol V-\boldsymbol U)$, so the squared endpoint error has the same relative reduction at fixed $t>0$. The GR00T convention $\tau=1-t$ reverses both velocity signs and preserves this comparison.

During search, Eq.~\eqref{eq:search} scores candidates using the predicted response. Write $\boldsymbol E_{\mathrm s}=\widehat{\Delta\boldsymbol V}-\Delta\boldsymbol V$ for the surrogate's response error. The predicted score $\widehat D(\boldsymbol q)$ and the measured score then satisfy
\begin{equation}
 \widehat D(\boldsymbol q)-D(\boldsymbol q)
 =2\langle\boldsymbol B+\Delta\boldsymbol V,\boldsymbol E_{\mathrm s}\rangle_{\boldsymbol M}
   +\|\boldsymbol E_{\mathrm s}\|_{\boldsymbol M}^2 .
 \label{eq:scoredifference}
\end{equation}
If $\|\boldsymbol E_{\mathrm s}\|_{\boldsymbol M}\leq\delta$, Cauchy--Schwarz gives
\begin{equation}
 |\widehat D(\boldsymbol q)-D(\boldsymbol q)|
 \leq 2\sqrt{D(\boldsymbol q)}\,\delta+\delta^2 .
 \label{eq:scorebound}
\end{equation}
Surrogate error can reverse a small predicted gain. The modified forward measures $D(\widehat{\boldsymbol q})$ directly for the acceptance test in Eq.~\eqref{eq:accept}.

\subsection{Fitting residuals at the candidate hidden states}
The modified forward verifies one joint candidate. For each adapter, Eq.~\eqref{eq:targetloss} pairs the resulting hidden state $\boldsymbol H_\ell^*=\boldsymbol H_\ell(\widehat{\boldsymbol q})$ with its complete residual target $\boldsymbol R_\ell^*=\boldsymbol R_\ell(\widehat{\boldsymbol q})$. Fix the other policy parameters and all forward inputs. Let $F_\ell$ map the post-injection state to the next site, with $F_M$ ending at the velocity readout. The candidate states obey
\begin{equation}
 \boldsymbol H_{\ell+1}^*=F_\ell(\boldsymbol H_\ell^*+\boldsymbol R_\ell^*),
 \qquad \boldsymbol H_{M+1}^*=\boldsymbol V(\widehat{\boldsymbol q}).
 \label{eq:transfer}
\end{equation}
The updated policy enters the first adapter at the same state. If the adapter produces $\boldsymbol R_1^*$ there, Eq.~\eqref{eq:transfer} gives the same input to the second adapter. Exact matching at each candidate state thus recovers the verified velocity on this sample in a native forward.

For approximate fits, let $\epsilon_\ell$ bound the updated adapter's fitting error at $\boldsymbol H_\ell^*$, and let $d_\ell$ measure the distance between its input in the updated policy and $\boldsymbol H_\ell^*$. Using norms over all positions that affect the output, and local Lipschitz constants $K_\ell$ for the updated adapter and $L_\ell$ for $F_\ell$, the triangle inequality gives
\begin{equation}
 d_1=0,\qquad d_{\ell+1}\leq L_\ell\big[(1+K_\ell)d_\ell+\epsilon_\ell\big].
 \label{eq:fitpropagation}
\end{equation}
In the masked output norm, the updated policy's error on this sample is at most $\sqrt{D(\widehat{\boldsymbol q})}+d_{M+1}$ by the triangle inequality. Since verification requires $D(\widehat{\boldsymbol q})\leq(1-\eta)D(\boldsymbol 0)$, a sufficient condition for retaining a gain over the native prediction is
\[
  \frac{d_{M+1}}{\sqrt{D(\boldsymbol 0)}} < 1-\sqrt{1-\eta}.
\]
At the training threshold $\eta=0.2$, this margin is about $10.6\%$ of the native velocity error in the same norm. A larger verified reduction leaves more room for residual fitting error.

\section{Implementation Details}
\label{app:implementation}
\textbf{Response surrogate.} At site $\ell$, the context encoder combines three features from the native forward: pre-injection hidden states, scale-normalized tactile residuals, and the predicted velocity. With $\overline{\boldsymbol V}$ denoting the masked native velocity aligned to the action positions, the context is
\begin{equation}
 \boldsymbol C_\ell=E_{\psi,\ell}\!\left(
 \concat[\operatorname{LN}(\boldsymbol H_\ell),\boldsymbol R_\ell/s_\ell,
 \overline{\boldsymbol V}],t\right).
 \label{eq:context}
\end{equation}
We detach these three cached features when training the surrogate. GR00T retains its state token in the context and reads out velocities at the action positions. Starting from $\boldsymbol Z_0=\boldsymbol 0$, the response blocks follow injection order:
\begin{equation}
 \boldsymbol Z_\ell=\mathcal T_\ell\!\left(\operatorname{FiLM}_\ell
   (\boldsymbol Z_{\ell-1}+s_\ell\boldsymbol Q_\ell\boldsymbol W_\ell^{\rm q},
     \boldsymbol C_\ell)\right).
 \label{eq:response}
\end{equation}
Here $\boldsymbol W_\ell^{\rm q}$ embeds the scaled coordinates in the surrogate and $\mathcal T_\ell$ denotes the site's Transformer block. The same network processes the candidate and zero coordinates in Eq.~\eqref{eq:anchor}.

\noindent\textbf{Candidate search.} Each fixed matrix $\boldsymbol P_\ell$ in Eq.~\eqref{eq:coordinates} has independent entries drawn from $\mathcal N(0,1/r)$. We compute $s_\ell$ over valid positions and hidden channels, with a floor of $10^{-3}$. During warm-up, bounded Gaussian proposals supply training responses. Once search is active, we initialize the coordinates at zero and optimize them with Adam. After each update, we rescale any site outside the bound in Eq.~\eqref{eq:domain} to its boundary. For each optimized sample, we retain the iterate with the lowest predicted error. A fraction of the batch continues to receive random proposals.

\section{Simulation Tasks and Evaluation}
\label{app:sim}
We use the six UniVTAC~\cite{chen2026univtac} tasks in the FTP-1 evaluation~\cite{yuan2026ftp1}. The two excluded tasks afford limited scope for evaluating contact-dependent corrections: Grasp Classify is near saturation in prior evaluations, and the Insert HDMI demonstrations align the plug before insertion~\cite{yuan2026ftp1}.

\noindent\textbf{Lift Bottle.} The robot grasps one end of a bottle lying beside a wall and stands it upright in the target region near the wall.

\noindent\textbf{Pull-out Key.} The robot turns a key already seated in a lock to an orientation that permits withdrawal. It must extract the key while maintaining its grasp and keeping the lock in place.

\noindent\textbf{Lift Can.} The robot grasps a can lying on its side, rotates it upright, and sets it on the tabletop.

\noindent\textbf{Put Bottle in Shelf.} The robot starts with an upright bottle in its gripper, lifts and tilts it near the shelf opening, and places it upright at the target location inside the shelf.

\noindent\textbf{Insert Hole.} The bore beneath the opening slopes in one of two directions. The robot adjusts the rod's lateral position and orientation, then advances it more than 4~cm along the bore.

\noindent\textbf{Insert Tube.} The tube starts slightly offset from a bore of fixed inclination. The robot aligns the tube and advances it more than 3~cm along the bore while maintaining its grasp.

\noindent\textbf{Training and evaluation.} The policies receive the robot state, a head-camera image, and the task instruction. Lift Can and Insert Tube also use a wrist camera. TRA and SuTaR encode one tactile image per gripper pad with the frozen T3 encoder~\cite{zhao2024t3}. Actions specify seven relative joint targets and an absolute gripper command. Table~\ref{tab:settings} lists the training settings.

\begin{table}[t]
\centering\small
\tabcaption{UniVTAC Training Settings}{tab:settings}
\begin{tabular*}{\columnwidth}{@{\extracolsep{\fill}}lr@{}}\toprule
Setting & Value \\\midrule
Demonstrations / updates per task & 50 / 20,000 \\
Global batch size / chunk length & 64 / 50 \\
SmolVLA injection blocks (zero-based) & 5, 7, 9, 11 \\
GR00T injection blocks (zero-based) & 10, 14, 18, 22 \\
Policy peak LR (SuTaR-S / SuTaR-G) & $10^{-4}$ / $1.5\!\times\!10^{-4}$ \\
Coordinate rank / surrogate width & 32 / 128 \\
Surrogate optimizer / learning rate & AdamW / $3\!\times\!10^{-4}$ \\
Surrogate warm-up (policy steps) & 5,000 \\
Minimum surrogate updates & 64 \\
Search steps / Adam step size & 12 / 0.05 \\
Decoded RMS radius $\rho$ / random fraction & 0.1 / 0.2 \\
Relative gain threshold $\eta$ & 0.2 \\
Residual-target loss weight & 0.1 \\\bottomrule
\end{tabular*}
\end{table}

We retain the original task budgets and count timeouts as failures. Each policy evaluated in this work runs 100 trials per task, and Table~\ref{tab:simulation} reports the unweighted mean of the six success rates. In simulation, we use temporal ensembling~\cite{zhao2023act}, querying the policy at each control step and executing the exponentially weighted mean of predictions for that step across overlapping action chunks.

\section{Real-Robot Experiments}
\label{app:real}
\textbf{Platforms and observations.} Bottle Uprighting and Peg Insertion use a six-joint UR arm with head and wrist RealSense cameras. Cable Connection uses two seven-joint Tianji arms with a head-mounted RealSense and an Orbbec Gemini 305 on each wrist. Each arm controls one Xense gripper. All three policies share the RGB views. TRA-G and SuTaR-G encode one enhanced difference image per fingertip. Each adapter attends to two tactile tokens for a single arm or four for two arms.

\noindent\textbf{Task prompts.}\newline
\emph{Bottle Uprighting.} ``Stand the bottle upright on the table.''\newline
\emph{Peg Insertion.} ``Align the peg with the hole and insert it.''\newline
\emph{Cable Connection.} ``Grasp the Ethernet plug with one arm and the socket with the other, then insert the plug.''

\noindent\textbf{Deployment and evaluation.} All policies train on the same 40 demonstrations per task using 50-action chunks. The robot executes the first 30 actions at 30~Hz before observing again. Table~\ref{tab:hardware} counts a failed trial once if it shows a bottle release error, uncoordinated peg advancement and correction, or ineffective connector adjustment.

\end{document}